\pdfoutput=1
\documentclass[10pt,twocolumn]{article}
\usepackage[margin=0.75in,columnsep=0.25in]{geometry}
\usepackage[T1]{fontenc}
\usepackage{lmodern}
\usepackage{amsmath,amssymb}
\usepackage{booktabs}
\usepackage{graphicx}
\usepackage{tabularx}
\usepackage{multirow}
\usepackage{xcolor}
\usepackage{enumitem}
\usepackage[numbers,sort&compress]{natbib}
\usepackage{tikz}
\usetikzlibrary{arrows.meta,positioning}
\usepackage[hidelinks]{hyperref}
\definecolor{clblue}{HTML}{2A78D6}
\definecolor{kporange}{HTML}{EB6834}
\definecolor{saqua}{HTML}{1BAF7A}

\newcommand{\R}{\mathbb{R}}

\newcolumntype{Y}{>{\raggedright\arraybackslash}X}

\title{What to Protect, and How:\\A Unified View of Subspace Protection in\\Parameter-Efficient Adaptation of Language Models}
\author{Zhiyong Jin\thanks{The work described herein was performed by the author in their own personal capacity and does not represent research performed at or views of Meta.}\\Meta\\\texttt{zhiyongjin@meta.com}}
\date{}

\begin{document}
\emergencystretch=2em
\maketitle

\begin{abstract}
Three research communities fight the same problem with the same tool. Continual-learning methods
keep a language model from forgetting earlier tasks by constraining its updates to directions that
earlier tasks do not use. Knowledge-preserving fine-tuning methods keep a single fine-tuning run from erasing
pretrained knowledge by placing low-rank adapters in directions that pretraining-like data does not use. Safety-preserving
methods keep fine-tuning from undoing alignment by steering updates away from directions that refusal
behavior depends on. All three estimate a \emph{protected subspace} from some reference data and
then keep parameter-efficient updates out of it. This survey organizes these methods along five design
axes: the data that defines what is protected, the space in which protection is expressed (activations,
gradients, weights, or adapter parameters), how it is enforced (initialization, architecture, hard
or soft projection, post-hoc correction), how the protected subspace evolves over time, and which
parameters it covers. The unified view exposes a shared and under-reported cost. Every protected
direction reduces plasticity, and because most methods only add directions, the cost grows with
the length of the task sequence. We argue that evaluations should report the accuracy at which each
task was learned alongside final accuracy and forgetting, separate data-free from data-storing methods,
and include long task sequences. A case study with standard baselines on RoBERTa-base and 3, 4 and 15 tasks illustrates each point.
We close with open problems: budgets for the protected subspace, the choice of reference data, task-agnostic
inference, and guarantees beyond first order.

\end{abstract}

\section{Introduction}

Fine-tuning changes what a pretrained model computes, and not only on the data it is fine-tuned on.
Sequential fine-tuning overwrites earlier tasks, a problem known as catastrophic
forgetting~\citep{mccloskey1989catastrophic}. It has been documented for large language models during
continual instruction tuning~\citep{luo2023empirical,scialom2022finetuned}. Even a single run of
fine-tuning on benign data can erase safety behavior that alignment put in place~\citep{qi2024finetuning}.
Low-rank adaptation (LoRA)~\citep{hu2022lora} reduces the problem but does not remove it: LoRA
``learns less and forgets less'' than full fine-tuning~\citep{biderman2024lora}, but it still forgets.

A common response, developed independently in three communities, is geometric. Pick a subspace
that matters for what should be preserved, and keep the update out of it.
\begin{itemize}[leftmargin=*]
  \item \textbf{Continual learning.} Gradient-projection methods such as OWM, OGD, GPM and
        Adam-NSCL~\citep{zeng2019owm,farajtabar2020ogd,saha2021gpm,wang2021nscl} keep updates orthogonal to the
        gradients or input features of earlier tasks. LoRA-based methods such as O-LoRA and
        InfLoRA~\citep{wang2023olora,liang2024inflora} carry the idea into adapters.
  \item \textbf{Knowledge-preserving fine-tuning.} CorDA, LoRA-Null and
        SC-LoRA~\citep{yang2024corda,tang2026loranull,luo2025sclora} use the activation covariance of
        pretraining-like or question-answering data to place adapters where they disturb this knowledge least. MiLoRA
        and OPLoRA~\citep{wang2025milora,xiong2025oplora} use the singular directions of the
        pretrained weights instead.
  \item \textbf{Safety preservation.} Safe LoRA~\citep{hsu2024safelora} projects LoRA weights onto an
        alignment subspace after training. SaLoRA~\citep{li2025salora} adds a fixed safety module, computed from
        safety data, to the adapter. GuardSpace~\citep{zhang2026guardspace} freezes
        safety-relevant components and projects updates into a null space that keeps refusals on
        harmful prompts unchanged. OGPSA~\citep{sun2026ogpsa} reverses the roles: it protects general capabilities while a
        model is being aligned.
\end{itemize}
These lines of work cite each other only occasionally, use different benchmarks, and describe the
same mechanism in different vocabulary.

\paragraph{Scope and relation to other surveys.} General continual-learning surveys~\citep{wang2024clsurvey}
and surveys of continual learning with pretrained models~\citep{zhou2024ptmcl} or large language
models~\citep{wu2024llmclsurvey,shi2024llmclsurvey} cover subspace methods as one family among many.
The survey closest in scope, by \citet{coleman2025pecft}, organizes parameter-efficient continual
fine-tuning by the type of adapter (adapters, LoRA, prompts) and evaluates methods on class-incremental
image classification with a ViT backbone. Surveys of harmful fine-tuning~\citep{huang2024harmfulft}
cover the safety side. We organize methods by \emph{what is protected and how}, across continual learning,
knowledge preservation and safety, and we focus on language models. This view groups methods that
share a mechanism, even when they come from different communities or use different adapters.

\paragraph{Contributions.}
\begin{enumerate}[leftmargin=*]
  \item A formulation that covers continual-learning, knowledge-preserving and safety-preserving subspace methods,
        built around a reference distribution, a protected subspace and an enforcement rule
        (\S\ref{sec:framework}).
  \item A taxonomy along five design axes, with 28 subspace methods and two non-subspace baselines classified in one table
        (\S\ref{sec:axes}, Table~\ref{tab:taxonomy}), and a comparison of enforcement rules by guarantee, cost and
        interaction with the optimizer (Table~\ref{tab:enforce}).
  \item An account of the stability-plasticity cost of protection. Most methods only grow the
        protected subspace, so plasticity falls with sequence length. A case study shows that final accuracy alone hides this
        cost, and a direct measurement shows how much of a new task's input and of each update the protection
        removes (\S\ref{sec:plasticity}).
  \item A guide to choosing a method, recommendations for evaluation and a list of open problems
        (\S\ref{sec:eval},~\ref{sec:open}).
\end{enumerate}

\section{Background}

\paragraph{Low-rank adaptation.} LoRA~\citep{hu2022lora} replaces the update of a frozen weight
$W_0\in\R^{d_\text{out}\times d_\text{in}}$ by a product $\Delta W=BA$ with $A\in\R^{r\times d_\text{in}}$,
$B\in\R^{d_\text{out}\times r}$ and $r\ll\min(d_\text{in},d_\text{out})$. The standard initialization
sets $B=0$ and draws $A$ at random. PiSSA~\citep{meng2024pissa} instead initializes the adapter from
the principal singular directions of $W_0$ to speed up adaptation. MiLoRA~\citep{wang2025milora} uses the
minor directions to leave the principal ones intact. The choice of initialization is itself a choice of which
subspace to disturb, a point we return to in \S\ref{sec:enforce}.

\paragraph{Continual learning.} A model learns tasks $\mathcal{T}_1,\dots,\mathcal{T}_T$ in sequence.
Let $a_{t,i}$ be the accuracy on task $i$ after training on task $t$. Common metrics are the final
average accuracy $\mathrm{ACC}=\frac1T\sum_i a_{T,i}$, backward transfer
$\mathrm{BWT}=\frac{1}{T-1}\sum_{i<T}(a_{T,i}-a_{i,i})$~\citep{lopezpaz2017gem}, and forgetting
$\frac{1}{T-1}\sum_{i<T}\max_{t<T}(a_{t,i}-a_{T,i})$~\citep{chaudhry2018rwalk}. We also use the
\emph{learning accuracy} $\mathrm{LA}=\frac1T\sum_i a_{i,i}$, the accuracy of each task right after it
was learned. \citet{chaudhry2018rwalk} call its shortfall relative to a reference learner
\emph{intransigence}. We call $\mathrm{LA}-\mathrm{ACC}=-\frac{T-1}{T}\mathrm{BWT}$ the \emph{drop}; it is at
most $\frac{T-1}{T}$ times the forgetting. Since $\mathrm{ACC}=\mathrm{LA}-\text{drop}$, a method can
score well on $\mathrm{ACC}$ by forgetting little or by learning a lot, and the two have different causes.
Language-model benchmarks are usually task-incremental: the task identity is known at test time, and each task has
its own label set or instruction.

\paragraph{Families of continual-learning methods.} Regularization methods penalize changes of
important parameters (EWC~\citep{kirkpatrick2017ewc}, SI~\citep{zenke2017si}) or of outputs
(LwF~\citep{li2018lwf}), or pull towards the pretrained weights (L2-SP~\citep{li2018l2sp}).
Replay methods store samples of earlier tasks~\citep{chaudhry2019tiny} or use them to constrain
gradients (GEM, A-GEM~\citep{lopezpaz2017gem,chaudhry2019agem}). Architecture methods allocate
task-specific parameters, for example prompt pools~\citep{wang2022l2p,razdaibiedina2023progressive,qin2022lfpt5}
or adapter selection~\citep{zhao2024sapt}. Subspace methods, the topic of this survey, sit between
regularization and architecture. Like regularization, they share parameters across tasks; like
architecture methods, they can give a guarantee for what they protect, although only for one layer and to
first order (\S\ref{sec:framework}).

\section{A Unified Formulation}\label{sec:framework}

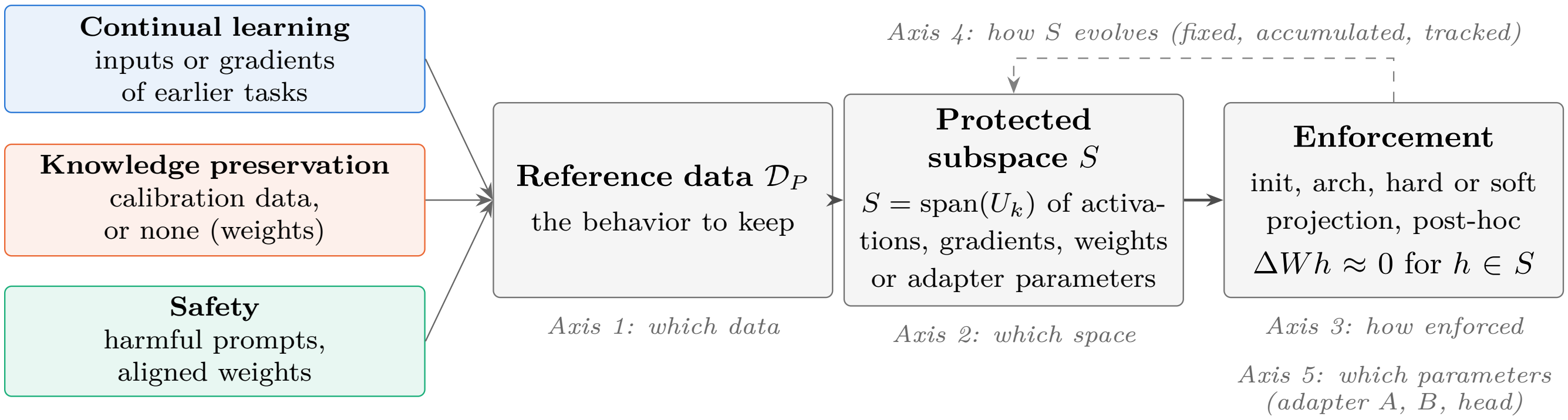
\begin{figure*}[t]
\centering
\resizebox{\linewidth}{!}{
\begin{tikzpicture}[
    font=\small, >={Stealth[length=5pt]},
    src/.style={draw=#1, fill=#1!10, rounded corners=2pt, align=center, text width=4.1cm, inner sep=3pt,
                minimum height=1.1cm, font=\footnotesize},
    stage/.style={draw=black!55, fill=black!4, rounded corners=2pt, align=center, text width=3.2cm,
                  inner sep=4pt, minimum height=2.0cm},
    axis/.style={font=\scriptsize\itshape, text=black!60, align=center},
  ]
  \node[src=clblue] (cl) at (0, 1.45) {\textbf{Continual learning}\\ inputs or gradients\\of earlier tasks};
  \node[src=kporange] (kp) at (0, 0) {\textbf{Knowledge preservation}\\ calibration data, or none (weights)};
  \node[src=saqua] (sa) at (0, -1.45) {\textbf{Safety}\\ harmful prompts, aligned weights};
  \node[stage] (d) at (4.6, 0) {\textbf{Reference data} $\mathcal{D}_P$\\[2pt]{\footnotesize the behavior to keep}};
  \node[stage] (s) at (8.2, 0) {\textbf{Protected subspace} $S$\\[2pt]{\footnotesize $S=\mathrm{span}(U_k)$ of
     activations, gradients, weights or adapter parameters}};
  \node[stage] (e) at (12.1, 0) {\textbf{Enforcement}\\[2pt]{\footnotesize init, arch, hard or soft projection,
     post-hoc}\\[2pt]$\Delta W h\approx 0$ for $h\in S$};
  \foreach \a in {cl, kp, sa} \draw[->, black!60] (\a.east) -- (d.west);
  \draw[->, black!70, thick] (d) -- (s);
  \draw[->, black!70, thick] (s) -- (e);
  \node[axis, below=2pt of d] {Axis 1: which data};
  \node[axis, below=2pt of s] {Axis 2: which space};
  \node[axis, below=2pt of e] (a3) {Axis 3: how enforced};
  \draw[->, black!50, dashed] (e.north) -- ++(0, 0.45) -| node[pos=0.25, above, axis] {Axis 4: how $S$ evolves
     (fixed, accumulated, tracked)} (s.north);
  \node[axis, below=1pt of a3, text width=3.4cm] {Axis 5: which parameters\\(adapter $A$, $B$, head)};
\end{tikzpicture}}
\caption{The unified formulation. Each community chooses reference data $\mathcal{D}_P$, derives a protected
subspace $S$ from it, and enforces that updates leave the layer output on $S$ unchanged. The five design axes of
\S\ref{sec:axes} are the choices made at each stage; Axis 4 applies when $S$ is updated over a sequence of tasks.}
\label{fig:framework}
\end{figure*}

Consider one linear layer $y=Wh$ that is being adapted, with $W=W_0+\Delta W$. A subspace-protection
method is defined by three objects (Figure~\ref{fig:framework}).

\paragraph{Reference distribution $\mathcal{D}_P$.} The data whose behavior should be preserved. It may be the inputs
of earlier tasks, a calibration set of pretraining-like text, harmful prompts with their refusals, data synthesized by the model, or nothing at all, in which
case the pretrained weights serve as a proxy.

\paragraph{Protected subspace $S$.} A low-dimensional subspace derived from $\mathcal{D}_P$. The most common
construction uses the uncentered covariance of layer inputs,
\begin{equation}
  C=\mathbb{E}_{h\sim\mathcal{D}_P}\!\left[hh^\top\right]=U\Lambda U^\top,\qquad S=\mathrm{span}(U_k),
  \label{eq:cov}
\end{equation}
where $k$ is the smallest number of eigenvectors whose eigenvalues reach a fraction $\epsilon$ of the
total (the \emph{energy} threshold of GPM~\citep{saha2021gpm}). Other constructions use stored gradients,
singular vectors of $W_0$, or the column space of earlier adapters.

\paragraph{Enforcement.} A rule that keeps the change of the model's function on $\mathcal{D}_P$ small. For the
activation subspace in Eq.~\eqref{eq:cov}, the hard version projects every update,
\begin{equation}
  \Delta W\leftarrow\Delta W\,(I-U_kU_k^\top),
  \label{eq:proj}
\end{equation}
which gives $\Delta W h=0$ for all $h\in S$. The layer output is then unchanged on any input that lies
in the protected subspace. For a LoRA product the change of $BA$ is, to first order,
$\mathrm{d}(BA)\,h=\mathrm{d}B\,(Ah)+B\,(\mathrm{d}A\,h)$. Protecting the output therefore requires either
projecting both factors, $\mathrm{d}A$ against the input subspace and $\mathrm{d}B$ against the subspace of $Ah$,
or freezing one factor and constraining the other. InfLoRA freezes a down-projection designed to avoid the
earlier inputs, so that only $B$ is trained and no projection is needed~\citep{liang2024inflora}. Softer rules down-weight directions by
importance~\citep{saha2023sgp}, add a penalty~\citep{wang2023olora,lu2025clora}, only initialize the
adapter outside $S$~\citep{yang2024corda,tang2026loranull}, or correct the weights after training~\citep{hsu2024safelora}.

\paragraph{What the formulation leaves out.} The guarantee concerns the output of one layer on inputs
in $S$. Inputs outside $S$, nonlinear interactions across layers, and second-order effects are not
covered. This is why \citet{springer2026collapse} argue that null-space methods for safety can fail in practice:
the directions that matter for alignment move during fine-tuning. \citet{steele2026geometry} argues
that, for LoRA, forgetting depends mainly on the angle between the gradient subspaces of successive tasks
rather than on adapter rank. Both results suggest that the protected subspace is a moving target.

\section{Five Design Axes}\label{sec:axes}

\begin{figure*}[t]
\centering
\resizebox{\linewidth}{!}{
\begin{tikzpicture}[
    font=\footnotesize,
    yr/.style={font=\footnotesize, text=black!60},
    m/.style={align=center, anchor=center, font=\scriptsize, text=black!85, inner sep=1pt},
  ]
  \def\xs{2.15}
  \foreach \y/\h/\name/\c in {0/2.5/{Continual\\learning}/clblue, -2.25/1.9/{Knowledge\\preservation}/kporange,
                             -3.75/1.0/Safety/saqua} {
    \fill[\c!8] (-0.5, \y-\h/2+0.05) rectangle (7*\xs+1.1,\y+\h/2-0.05);
    \fill[\c] (-0.5, \y-\h/2+0.05) rectangle (-0.42, \y+\h/2-0.05);
    \node[align=right, anchor=east, font=\footnotesize\bfseries, text=\c!80!black] at (-0.6, \y) {\name};
  }
  \foreach \yr [count=\i from 0] in {2019, ..., 2026} {
    \node[yr] at (\i*\xs+0.2, 1.6) {\yr};
    \draw[black!30] (\i*\xs+0.2, 1.3) -- (\i*\xs+0.2, 1.42);
  }
  \node[m, fill=clblue!8] at (0*\xs+0.2, 0) {OWM};
  \node[m, fill=clblue!8] at (1*\xs+0.2, 0) {OGD\\Orthog-Subspace};
  \node[m, fill=clblue!8] at (2*\xs+0.2, 0) {GPM\\Adam-NSCL};
  \node[m, fill=clblue!8] at (3*\xs+0.2, 0) {TRGP};
  \node[m, fill=clblue!8] at (4*\xs+0.2, 0) {SGP\\O-LoRA};
  \node[m, fill=clblue!8] at (5*\xs+0.2, 0) {InfLoRA};
  \node[m, fill=clblue!8] at (6*\xs+0.2, 0) {N-LoRA\\OLieRA\\GORP\\DOC};
  \node[m, fill=clblue!8] at (7*\xs+0.2, 0) {NESS\\Sculpting\\Subspaces\\OSW\\Muon-OGD};
  \node[m, fill=kporange!8] at (5*\xs+0.2, -2.25) {CorDA};
  \node[m, fill=kporange!8] at (6*\xs+0.2, -2.25) {SC-LoRA\\MiLoRA\\OPLoRA\\CLoRA};
  \node[m, fill=kporange!8] at (7*\xs+0.2, -2.25) {LoRA-Null\\EoupCT};
  \node[m, fill=saqua!8] at (5*\xs+0.2, -3.75) {Safe LoRA};
  \node[m, fill=saqua!8] at (6*\xs+0.2, -3.75) {SaLoRA};
  \node[m, fill=saqua!8] at (7*\xs+0.2, -3.75) {GuardSpace\\OGPSA};
\end{tikzpicture}}
\caption{The subspace-protection methods of Table~\ref{tab:taxonomy} by year of publication and setting. Continual
learning has used the idea since 2019; knowledge- and safety-preserving fine-tuning adopted it with LoRA from 2024.}
\label{fig:timeline}
\end{figure*}
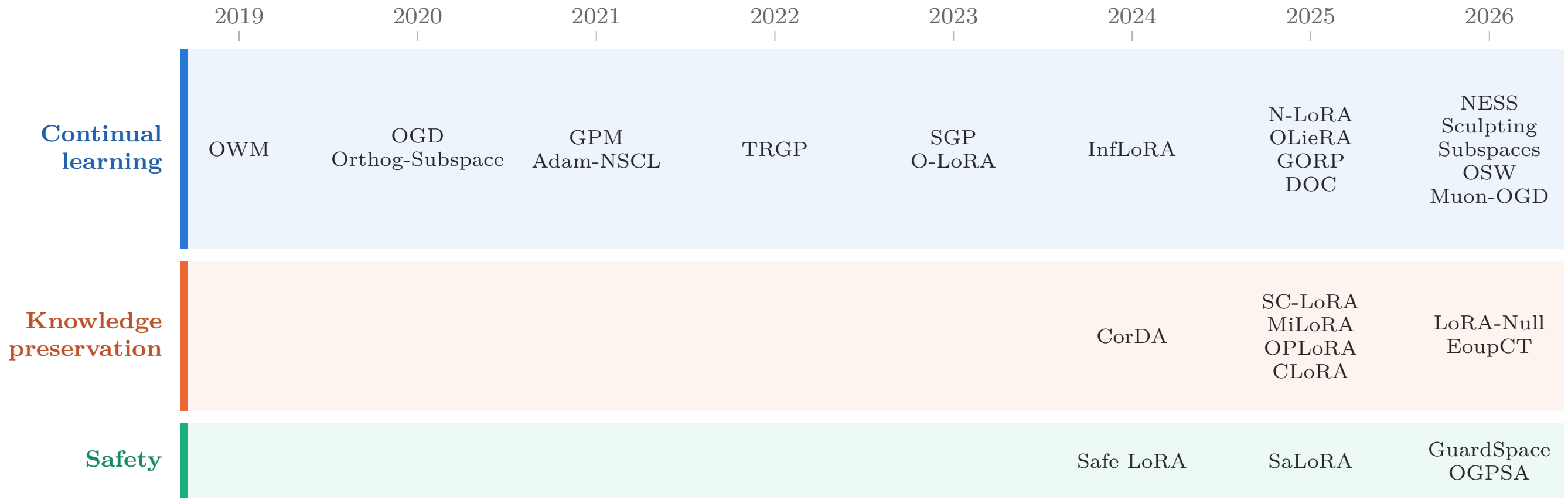

Table~\ref{tab:taxonomy} places representative methods along the five axes, and Figure~\ref{fig:timeline} orders
them by year and setting. We discuss each axis in turn.

\begin{table*}[tp]
\centering
\caption{Subspace-protection methods along the design axes. Setting: CL = continual learning across tasks,
KP = knowledge preservation in a single fine-tuning run, S = safety or alignment.
Enforcement: init = adapter initialization only, arch = structural constraint (frozen or designed factor, per-task
adapter), proj = hard projection, soft = penalty or importance-weighted projection, post = correction
after training. Dynamics: fixed = estimated once; accum = grows with every task; tracked = re-estimated
as it drifts; re-est.\ = re-estimated from stored samples before every task.}
\label{tab:taxonomy}
\footnotesize
\setlength{\tabcolsep}{3pt}
\renewcommand{\arraystretch}{0.96}
\begin{tabularx}{\textwidth}{@{}>{\raggedright\arraybackslash}p{2.6cm} c Y >{\raggedright\arraybackslash}p{2.7cm} >{\raggedright\arraybackslash}p{2.2cm} l@{}}
\toprule
Method & Setting & Reference data $\mathcal{D}_P$ & Space & Enforcement & Dynamics \\
\midrule
OWM~\citep{zeng2019owm} & CL & earlier tasks & activations & proj & accum \\
OGD~\citep{farajtabar2020ogd} & CL & earlier tasks & gradients & proj & accum \\
Orthog-Subspace~\citep{chaudhry2020orthog} & CL & none (task identity) & features (per-task projection) & arch & fixed \\
GPM~\citep{saha2021gpm} & CL & earlier tasks & activations & proj & accum \\
Adam-NSCL~\citep{wang2021nscl} & CL & earlier tasks & feature covariance & proj (null space) & accum \\
TRGP~\citep{lin2022trgp} & CL & earlier tasks & activations & proj + scaled reuse & accum \\
SGP~\citep{saha2023sgp} & CL & earlier tasks & activations & soft & accum \\
O-LoRA~\citep{wang2023olora} & CL & earlier adapters & adapter parameters & arch + soft & accum \\
InfLoRA~\citep{liang2024inflora} & CL & earlier tasks & activations & arch (designed $A$) & accum \\
NESS~\citep{pham2026ness} & CL & earlier tasks & activations (strict null space) & arch (frozen null-space $A$) & accum \\
N-LoRA~\citep{yang2025nlora} & CL & earlier adapters & adapter parameters & soft (sparsity) & accum \\
OLieRA~\citep{cao2025oliera} & CL & earlier adapters & adapter parameters & arch (multiplicative) & accum \\
GORP~\citep{wang2025gorp} & CL & training gradients & low-rank gradient space & proj & accum \\
Sculpting Subspaces~\citep{nayak2025sculpting} & CL & earlier tasks & weights (adaptive SVD) & proj & accum \\
DOC~\citep{zhang2025doc} & CL & earlier tasks & functional directions & proj & tracked \\
OSW~\citep{meng2026osw} & CL & stored samples of earlier tasks & LoRA-parameter gradients & proj (gradient) & re-est. \\
Muon-OGD~\citep{lu2026muonogd} & CL & pretrained weights & weights (top singular directions) & proj (in optimizer) & fixed \\
\midrule
CorDA (KP mode)~\citep{yang2024corda} & KP & QA calibration data & activation-weighted weights & init & fixed \\
LoRA-Null~\citep{tang2026loranull} & KP & pretraining-like data & activations & init (null space) & fixed \\
SC-LoRA~\citep{luo2025sclora} & KP & task + preserved data & activation covariance & arch (subspace) & fixed \\
MiLoRA~\citep{wang2025milora} & KP & none (weights) & minor singular directions & init & fixed \\
OPLoRA~\citep{xiong2025oplora} & KP & none (weights) & top singular directions & proj (two-sided) & fixed \\
CLoRA~\citep{lu2025clora} & KP & none & update matrix & soft & fixed \\
EoupCT~\citep{wang2026eoupct} & KP/CL & synthesized pseudo data & pretraining gradients & proj (Pareto) & fixed \\
\midrule
Safe LoRA~\citep{hsu2024safelora} & S & base and aligned weights & weights & post & fixed \\
SaLoRA~\citep{li2025salora} & S & safety data & activations & arch + init & fixed \\
GuardSpace~\citep{zhang2026guardspace} & S & harmful prompts & activation covariance & arch + proj & fixed \\
OGPSA~\citep{sun2026ogpsa} & S & general-capability data & gradients & proj & fixed \\
\midrule
EWC~\citep{kirkpatrick2017ewc} (contrast) & CL & earlier tasks & parameters (Fisher) & soft & accum \\
Replay~\citep{chaudhry2019tiny} (contrast) & CL & stored samples & data & none & accum \\
\bottomrule
\end{tabularx}
\end{table*}

\subsection{Axis 1: Which data defines what is protected}\label{sec:data}

The reference distribution decides what the method considers worth keeping, and it varies most across
communities.

\paragraph{Earlier tasks.} Continual-learning methods protect the inputs or gradients of
finished tasks~\citep{zeng2019owm,farajtabar2020ogd,saha2021gpm,wang2021nscl,liang2024inflora}. They need no stored
data, only a basis or a covariance summary, which is why they are attractive when replay is not allowed.
They protect \emph{all} inputs of a task, including those the model gets wrong. OSW is an exception to the
first point: it keeps a small anchor set of earlier samples and re-estimates the protected subspace from it
before every task~\citep{meng2026osw}.

\paragraph{Calibration data for pretrained knowledge.} Knowledge-preserving methods need a proxy for
``what the model knows''. CorDA uses question-answering data in its knowledge-preserving mode~\citep{yang2024corda};
LoRA-Null samples a small amount of pretraining-like data~\citep{tang2026loranull}; SC-LoRA balances
task data against data representing the knowledge to keep~\citep{luo2025sclora}. The result depends on
how representative this proxy is. When the pretraining data is not available, EoupCT synthesizes pseudo data with
a learnable soft prompt and estimates pretraining gradients from it~\citep{wang2026eoupct}.

\paragraph{Behavior-specific data.} Safety methods use harmful prompts and refusals~\citep{li2025salora,zhang2026guardspace}.
OGPSA uses a small set of general-capability data to protect capabilities while a model is being aligned~\citep{sun2026ogpsa}.
In both cases the reference data defines a behavior, not a task.

\paragraph{The model's own outputs.} Evidence that the choice of samples matters comes from
training data rather than subspaces: fine-tuning on responses generated by a language model forgets less
than fine-tuning on reference answers, because generated responses contain fewer high-perplexity
tokens~\citep{wu2025lowppl}, and replaying self-generated samples nearly
removes forgetting~\citep{marek2026forgetting}. Whether a similar selection, for example of correctly
predicted or confident samples, changes the protected subspace itself, compared with using all inputs of a
task, has to our knowledge not been studied.

\paragraph{No data.} MiLoRA and OPLoRA use the singular directions of the pretrained
weights~\citep{wang2025milora,xiong2025oplora}; Safe LoRA uses the difference between base and aligned
weights~\citep{hsu2024safelora}. These methods are cheap and need no data, but the weight spectrum is only an
indirect proxy for the behavior one wants to keep.

\subsection{Axis 2: In which space protection is expressed}

\paragraph{Activations.} The input covariance of a layer, Eq.~\eqref{eq:cov}, is the most common
choice~\citep{saha2021gpm,wang2021nscl,liang2024inflora,tang2026loranull,zhang2026guardspace}.
It gives an exact first-order guarantee for the layer output and costs one $d_\text{in}\times d_\text{in}$
matrix per layer. For LoRA the down-projection $A$ sees the layer input, but the up-projection $B$ sees the
$r$-dimensional code $Ah$, so its protected subspace lives in a much smaller space.

\paragraph{Gradients.} OGD stores gradients of earlier tasks~\citep{farajtabar2020ogd}; OGPSA and EoupCT
estimate a low-rank subspace of gradients on reference data~\citep{sun2026ogpsa,wang2026eoupct}; GORP
works in a shared low-rank gradient subspace~\citep{wang2025gorp}. OSW collects the gradients of the LoRA
parameters during a short probing pass on stored samples of earlier tasks, without updating the model, and
protects their top singular directions~\citep{meng2026osw}. Gradient subspaces target the loss
directly but depend on the current parameters and go stale as training proceeds.

\paragraph{Weights.} Singular directions of $W_0$ are used by MiLoRA, OPLoRA, PiSSA (in the opposite
direction), Sculpting Subspaces and Muon-OGD~\citep{wang2025milora,xiong2025oplora,meng2024pissa,nayak2025sculpting,lu2026muonogd}.

\paragraph{Adapter parameters.} O-LoRA, N-LoRA and OLieRA constrain the parameters of the current adapter
relative to earlier adapters~\citep{wang2023olora,yang2025nlora,cao2025oliera}. Orthogonality of
adapter parameters is a weaker guarantee than orthogonality of activations: two orthogonal down-projections can
still change the output on the same input. N-LoRA argues that collisions between task-specific
parameters matter more than non-orthogonality~\citep{yang2025nlora}.

\paragraph{Functional directions.} DOC tracks directions of the model's function that drift during
fine-tuning and keeps new updates orthogonal to the tracked ones~\citep{zhang2025doc}.

\subsection{Axis 3: How protection is enforced}\label{sec:enforce}

\begin{figure*}[t]
\centering
\resizebox{\linewidth}{!}{
\begin{tikzpicture}[
    font=\footnotesize, >={Stealth[length=4.5pt]},
    sub/.style={black!45, line width=2.2pt},
    raw/.style={->, black!45, thick, dashed},
    upd/.style={->, clblue, very thick},
    lab/.style={font=\footnotesize, text=black!70},
    ttl/.style={font=\small\bfseries, anchor=west},
  ]
  \foreach \i/\name in {0/(a) Hard projection, 1/(b) Soft projection, 2/(c) Initialization only,
                        3/(d) Post-hoc correction} {
    \begin{scope}[xshift=\i*4.7cm]
      \draw[sub] (-0.2, 0) -- (3.4, 0) node[below left, lab] {$S$};
      \draw[black!20] (0, -0.3) -- (0, 2.1);
      \node[ttl] at (-0.3, 2.55) {\name};
    \end{scope}
  }
  \draw[raw] (0, 0) -- (2.4, 1.7) node[right, lab] {$g$};
  \draw[upd] (0, 0) -- (0, 1.7) node[above, lab, text=clblue] {projected};
  \begin{scope}[xshift=4.7cm]
    \draw[raw] (0, 0) -- (2.4, 1.7) node[right, lab] {$g$};
    \draw[upd] (0, 0) -- (0.8, 1.7) node[above, lab, text=clblue] {partly projected};
  \end{scope}
  \begin{scope}[xshift=9.4cm]
    \draw[upd] (0, 0) -- (0, 0.9) node[left, lab, text=clblue] {step 0};
    \draw[->, clblue, thick, dashed] (0, 0.9) .. controls (0.3, 1.5) and (1.4, 1.7) .. (2.4, 1.7)
      node[below, lab, text=clblue] {later steps};
  \end{scope}
  \begin{scope}[xshift=14.1cm]
    \draw[raw] (0, 0) -- (2.4, 1.7) node[right, lab] {trained};
    \draw[upd] (0, 0) -- (0, 1.7) node[above, lab, text=clblue] {corrected};
  \end{scope}
\end{tikzpicture}}
\caption{Enforcement rules for one update, drawn in a plane whose horizontal direction is the protected subspace
$S$. (a) Hard projection removes the component of every step in $S$. (b) Soft projection removes it only partly,
by importance. (c) Initialization places the adapter outside $S$; training afterwards is unconstrained.
(d) Post-hoc correction trains freely and projects the finished update. Architectural constraints (frozen or designed
factors) give the result of (a) by construction.}
\label{fig:enforce}
\end{figure*}
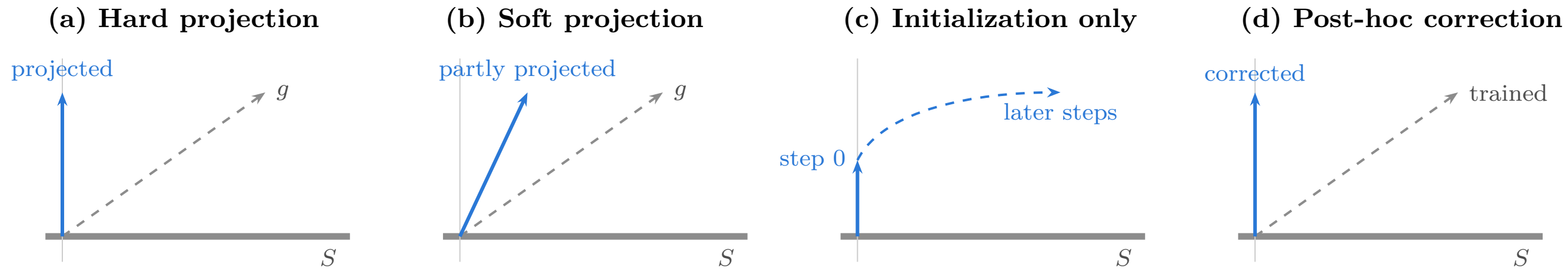

\paragraph{Initialization only.} CorDA, LoRA-Null and MiLoRA place the adapter outside the protected
subspace at initialization~\citep{yang2024corda,tang2026loranull,wang2025milora}. Training is then
unconstrained, so the guarantee holds at step zero and erodes afterwards. These methods add no training cost.

\paragraph{Architecture.} Orthog-Subspace assigns each task a fixed projection of the features, mutually
orthogonal across tasks~\citep{chaudhry2020orthog}. InfLoRA designs the down-projection of each new task to avoid the earlier tasks'
input subspace and trains only the up-projection~\citep{liang2024inflora}. O-LoRA learns each task in a
new adapter~\citep{wang2023olora}. SC-LoRA restricts the adapter to a chosen subspace~\citep{luo2025sclora}.
SaLoRA adds a fixed safety module to the LoRA branch and initializes the trainable factors for the task~\citep{li2025salora}.
GuardSpace freezes the safety-relevant part of the weights~\citep{zhang2026guardspace}. The guarantee
holds throughout training, at the cost of fixing part of the adapter for the whole task.

\paragraph{Hard projection.} OWM, GPM, Adam-NSCL, OGPSA and DOC project every step
(Eq.~\eqref{eq:proj}, Figure~\ref{fig:enforce}a)~\citep{zeng2019owm,saha2021gpm,wang2021nscl,sun2026ogpsa,zhang2025doc}. One
practical detail matters with adaptive optimizers: Adam rescales each coordinate~\citep{kingma2015adam},
so a projected gradient no longer yields a projected update. Adam-NSCL builds the projection into the
optimizer~\citep{wang2021nscl}; a simpler alternative is to project the parameter update that the optimizer
produces instead of the gradient. Both keep the update inside the allowed subspace, but neither lets the
optimizer choose its step there (see below). Projecting only the gradient that is passed to Adam, as
OSW does with AdamW~\citep{meng2026osw}, keeps the update orthogonal to the protected directions only approximately.

\paragraph{Projection versus parametrization.} The same constraint, an update orthogonal to the protected
subspace $S$, can be enforced in two ways. Projection lets the optimizer compute a step in the full parameter
space and removes its component in $S$ (GPM, Adam-NSCL, OGPSA, DOC). Parametrization writes the trainable
factor in a basis of the allowed subspace, so that every step satisfies the constraint by construction: InfLoRA
trains the up-projection on a designed down-projection~\citep{liang2024inflora}, NESS trains it on a frozen basis
of the null space of the earlier tasks' inputs~\citep{pham2026ness}, and SC-LoRA restricts the adapter to a chosen
subspace~\citep{luo2025sclora}. For plain gradient descent with an orthonormal basis the two coincide. For
adaptive optimizers they do not: Adam's per-coordinate normalization is computed in the original coordinates,
so the projected step is the part of a step chosen for the whole space that happens to lie in the allowed
subspace, and the smaller that subspace, the less of the step is left. A parametrized factor instead receives
an adaptive step in the coordinates of the allowed subspace. The price of parametrization is that the
subspace is fixed while the factor is trained; following a subspace that is re-estimated during training
requires re-parametrizing, whereas projection can use the current estimate at every step. Muon-OGD takes a
third route for the Muon optimizer: it adds the constraint to the momentum through dual variables before the
Newton--Schulz orthogonalization, so that the optimizer chooses its step under the constraint, which then holds
approximately after one or two dual updates per step~\citep{lu2026muonogd}.

\paragraph{Soft projection and penalties.} SGP scales each protected direction by its
importance~\citep{saha2023sgp}; O-LoRA, N-LoRA and CLoRA add a penalty to the
loss~\citep{wang2023olora,yang2025nlora,lu2025clora}. Soft rules trade the guarantee for plasticity and
add a hyper-parameter that controls the balance.

\paragraph{Post-hoc correction.} Safe LoRA projects trained LoRA weights onto an alignment subspace,
in selected layers, without retraining~\citep{hsu2024safelora}. It is the only family that can be applied
to an adapter trained by someone else.

\paragraph{Summary.} Table~\ref{tab:enforce} compares the enforcement rules by what they guarantee, what they
store and cost, and how they interact with an adaptive optimizer. No rule is best on all four: the rules that
guarantee most during training either fix part of the adapter or remove part of every step.

\begin{table*}[t]
\centering
\caption{Enforcement rules compared. Guarantee: what holds for the layer output on inputs in the protected
subspace $S$ during training (always to first order and for one layer, \S\ref{sec:framework}). Memory is per adapted
layer with input dimension $d_\text{in}$ and protected rank $k$. Optimizer: what happens to the step of Adam or a
similar adaptive optimizer.}
\label{tab:enforce}
\footnotesize
\setlength{\tabcolsep}{4pt}
\renewcommand{\arraystretch}{1.12}
\begin{tabularx}{\textwidth}{@{}>{\raggedright\arraybackslash}p{2.3cm} >{\raggedright\arraybackslash}p{3.0cm}
  >{\raggedright\arraybackslash}p{3.2cm} Y >{\raggedright\arraybackslash}p{2.6cm}@{}}
\toprule
Enforcement & Guarantee during training & Memory and compute & Optimizer & Examples \\
\midrule
Initialization only & at step 0, then erodes & one decomposition before training; none during it &
  unconstrained, full step & CorDA, LoRA-Null, MiLoRA \\
\addlinespace[3pt]
Architecture (frozen or designed factor) & exact on $S$ as estimated at task start & a basis
  ($d_\text{in}\times k$ or its complement); fewer trainable parameters & adaptive step in the coordinates of the
  allowed subspace; capacity set by the frozen part & InfLoRA, NESS, SC-LoRA, GuardSpace \\
\addlinespace[3pt]
Hard projection of the update & exact on the current estimate of $S$ & covariance $O(d_\text{in}^2)$, an
  eigendecomposition per refresh, a projection per step & removes the part of every step that lies in $S$; most
  of it for factors whose protected subspace is large (Fig.~\ref{fig:cost}b) & GPM, Adam-NSCL, OGPSA, DOC \\
\addlinespace[3pt]
Projection of the gradient only & exact with SGD; approximate with Adam & as hard projection &
  per-coordinate rescaling moves the step back into $S$ & OGD, OSW \\
\addlinespace[3pt]
Constraint inside the optimizer & approximate (a few dual steps per update) & protected directions and dual
  variables & the optimizer chooses its step under the constraint & Muon-OGD \\
\addlinespace[3pt]
Soft projection or penalty & none; trade-off set by a weight & as hard projection, or earlier adapters &
  full step, partly damped in $S$ & SGP, O-LoRA, N-LoRA, CLoRA \\
\addlinespace[3pt]
Post-hoc correction & none during training; after correction for the finished update & one projection
  after training & unconstrained & Safe LoRA \\
\bottomrule
\end{tabularx}
\end{table*}

\subsection{Axis 4: How the protected subspace evolves}

Knowledge- and safety-preserving methods estimate the subspace once. Continual-learning methods must decide
what happens after each task, and most choose to \emph{accumulate}: the basis of task $t$ is merged into
a memory that only grows~\citep{saha2021gpm,liang2024inflora}. Accumulation keeps old tasks
safe but steadily shrinks the space left for new ones (\S\ref{sec:plasticity}). Four alternatives exist.
TRGP reuses the frozen subspaces of related earlier tasks through a learned scaling instead of blocking them
completely~\citep{lin2022trgp}. SGP keeps weak directions partly open~\citep{saha2023sgp}. DOC re-estimates the
protected directions as they drift~\citep{zhang2025doc}. OSW keeps no memory of subspaces: before every
task it re-estimates a fixed number of protected directions from a small stored sample of the earlier
tasks~\citep{meng2026osw}, giving up the data-free property for a subspace whose size does not grow. A fifth
option, an explicit budget such as a decaying
memory or a cap on the protected rank, is natural but has received little study.

\subsection{Axis 5: Which parameters are covered}

Most LoRA-based methods protect only the adapter. In classification with a shared output head the head
is a second path for interference, and how it is treated changes the outcome. In the setting of the case study
below (CL-3), freezing the shared layers of the head after the first task lowers final accuracy for every
baseline: sequential LoRA from 78.4 to 63.9\%, EWC from 85.2 to 77.0\%, O-LoRA from 74.3 to 66.5\% and
InfLoRA from 68.8 to 68.1\%. Within the adapter, protecting only $A$ or only $B$ leaves a first-order path
open (\S\ref{sec:framework}), unless the other factor is frozen or designed, as in InfLoRA.

\section{The Cost of Protection: Plasticity}\label{sec:plasticity}

Subspace methods are usually evaluated by final accuracy and forgetting. Both hide what protection costs.
Every protected direction is a direction in which new tasks can no longer learn. With accumulation the
protected subspace grows with every task, so the cost should grow with sequence length. Loss of plasticity
in long training runs is a known phenomenon for unconstrained networks~\citep{dohare2024plasticity}.
Subspace protection adds an explicit, designed version of it.

\paragraph{Case study.} We illustrate the point with standard baselines on RoBERTa-base~\citep{liu2019roberta}:
LoRA with rank 8 on the query and value projections, a shared classification head, and task-incremental evaluation (each
sample only competes among the classes of its own task). We use three benchmarks: CL-3 (SST-2~\citep{socher2013sst}, AG News~\citep{zhang2015character},
MNLI~\citep{williams2018mnli}; 10k training samples per task, full test or validation sets); CL-4, the standard four-task benchmark of O-LoRA (DBpedia, Yahoo and AG News from \citet{zhang2015character}, and
Amazon reviews, for which we use the English part of the Multilingual Amazon Reviews Corpus~\citep{keung2020marc} with
its five star classes; 1000 training and 500 test samples per class; three orders $\times$ three seeds); and
CL-15, the 15-task sequence of \citet{razdaibiedina2023progressive}, which adds Yelp~\citep{zhang2015character},
IMDB~\citep{maas2011imdb}, the GLUE tasks MNLI, QQP, RTE and SST-2~\citep{wang2019glue} and the SuperGLUE
tasks~\citep{wang2019superglue} BoolQ~\citep{clark2019boolq}, CB~\citep{demarneffe2019cb},
COPA~\citep{roemmele2011copa}, MultiRC~\citep{khashabi2018multirc} and WiC~\citep{pilehvar2019wic} to the four tasks
of CL-4 (orders 4--6 of O-LoRA; 1000 training samples per task, up to 500 evaluation samples per class from the GLUE and
SuperGLUE validation sets; one seed per order; sources in Appendix~\ref{app:data}). Every task is
trained for two epochs. EWC uses $\lambda=10$ from a grid, replay keeps 200 samples per earlier task, InfLoRA uses the
GPM threshold 0.97 and O-LoRA the penalty weight 0.5. Table~\ref{tab:case} decomposes final accuracy into learning
accuracy and drop.

\begin{table*}[t]
\centering
\caption{Learning accuracy (LA, accuracy of each task right after it was learned) and final average accuracy
(ACC), in \%, for RoBERTa-base with LoRA. Sequential = plain LoRA fine-tuning. Multi-task trains on all tasks
at once (CL-4 and CL-15: one run); its LA equals its ACC. On CL-4, O-LoRA and InfLoRA use one seed per order.}
\label{tab:case}
\small
\begin{tabular}{@{}lcccccc@{}}
\toprule
 & \multicolumn{2}{c}{CL-3 (3 seeds)} & \multicolumn{2}{c}{CL-4 (3 orders $\times$ 3 seeds)} & \multicolumn{2}{c}{CL-15 (3 orders)} \\
\cmidrule(lr){2-3}\cmidrule(lr){4-5}\cmidrule(lr){6-7}
Method & LA & ACC & LA & ACC & LA & ACC \\
\midrule
Sequential & 87.43 & 78.36 & 80.68 & 75.26 & 65.26 & 53.80 \\
EWC & 86.48 & 85.22 & 80.41 & 78.55 & 64.92 & 62.13 \\
Replay (stores data) & 87.56 & 85.60 & 80.62 & 78.12 & 66.70 & 66.66 \\
O-LoRA & 87.20 & 74.29 & 80.53 & 76.19 & 64.67 & 58.13 \\
InfLoRA & 69.60 & 68.77 & 76.54 & 76.21 & 44.88 & 45.00 \\
\midrule
Multi-task (upper bound) & -- & 87.24 & -- & 80.40 & -- & 65.89 \\
\bottomrule
\end{tabular}
\end{table*}

\begin{figure*}[t]
\centering
\includegraphics[width=\linewidth]{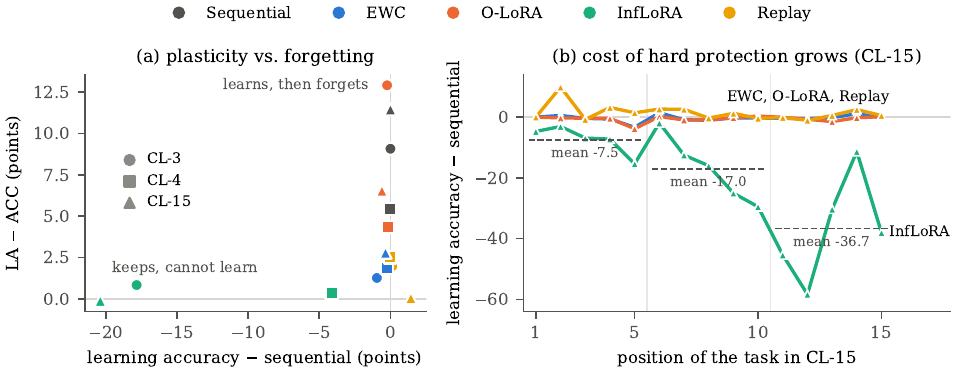}
\caption{Baselines of Table~\ref{tab:case}. (a) Learning accuracy relative to sequential LoRA against the drop
LA $-$ ACC; colour is the method, shape the benchmark. Methods sit either at the top (they learn, then forget) or
on the left (they keep, but cannot learn); EWC and replay come closest to the lower right corner. (b) CL-15: learning
accuracy of each task relative to sequential LoRA by its position in the sequence, mean of three task orders; dashed
lines are the InfLoRA means over positions 1--5, 6--10 and 11--15.}
\label{fig:case}
\end{figure*}

Three observations follow.
\begin{enumerate}[leftmargin=*]
  \item \textbf{Two different failure modes.} O-LoRA, which keeps adapters apart by a soft penalty on their parameters,
        learns as well as sequential LoRA (within 0.6 points of LA on every benchmark) but drops 4--13 points from LA to ACC.
        InfLoRA, which designs its down-projections to avoid all earlier inputs, drops less than one point
        but learns far worse: $-17.8$ (CL-3), $-4.1$ (CL-4) and $-20.4$ (CL-15) points of learning accuracy. Hard
        protection moves the problem from stability to plasticity (Fig.~\ref{fig:case}a).
  \item \textbf{The cost of hard protection grows with sequence length.} On CL-15 the learning gap of InfLoRA
        relative to sequential LoRA averages $-7.5$ points over the first five positions of the sequence, $-17.0$
        over the middle five and $-36.7$ over the last five. The gaps of EWC and O-LoRA stay within about one point at every
        stage. This is the pattern expected from a protected subspace that only grows (Fig.~\ref{fig:case}b).
  \item \textbf{Final accuracy alone would have hidden all of this.} On CL-4, InfLoRA and O-LoRA reach the same final
        accuracy (76.21 and 76.19\%) for opposite reasons: one cannot learn, the other forgets. Only the decomposition
        shows which remedy each method needs.
\end{enumerate}

\begin{figure*}[t]
\centering
\includegraphics[width=\linewidth]{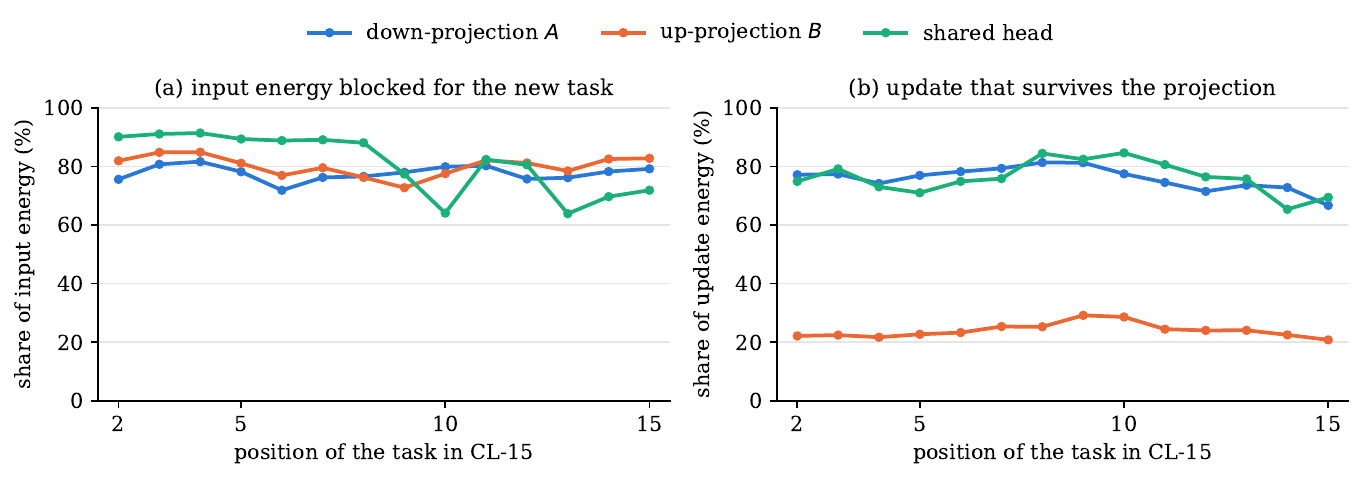}
\caption{Two-factor projection on CL-15 (RoBERTa-base, LoRA rank 8), mean over layers. (a) Share of each new task's
input energy that lies in the subspace protected for the earlier tasks, per factor (one run, order 4). (b) Share of
the energy of each Adam update that survives the projection (mean of the three orders). The first task has nothing
to protect and is omitted.}
\label{fig:cost}
\end{figure*}

\paragraph{What the protection blocks.} Learning accuracy shows the cost only indirectly. Figure~\ref{fig:cost}
measures it at the source for two-factor projection, which projects the Adam update of $A$ against the earlier
tasks' input subspace, that of $B$ against the subspace of $Ah$, and that of the shared head against its inputs
(energy $\epsilon=0.8$, protected rank capped at half the dimension, no decay), on CL-15. From the second task on,
72--82\% of a new task's input energy to $A$ lies in the subspace protected for the earlier tasks (one run, order 4),
and only 21--29\% of each update of $B$ survives the projection (mean of three orders). Both shares are reached at the
second task and change little afterwards. This is consistent with anisotropic activations: a few directions carry
most of the input energy of every task~\citep{ethayarajh2019contextual}, and the first task already protects them.
With an energy threshold and a rank cap, most of the cost is therefore paid at once and does not grow; InfLoRA,
which accumulates without a cap, shows the gradual growth of Figure~\ref{fig:case}b instead.

\paragraph{Replay is not a like-for-like baseline.} On CL-15 replay reaches 66.66\%, above even multi-task
training (65.89\%, one run). With 200 stored samples per earlier task and 1000 new samples per task,
replayed data makes up about three quarters of the training set by the last task (2800 of 3800 samples).
Late in the sequence, the setting is then close to multi-task training. Replay's advantage therefore depends on the
size of the buffer relative to the new data, and it stores raw data, which data-free methods are designed to avoid.
Comparisons should report this ratio or fix the total buffer size.

\section{Benchmarks and Evaluation Practice}\label{sec:eval}

\paragraph{Benchmarks.} For encoder and encoder-decoder models, the four-task benchmark of O-LoRA
(DBpedia, Amazon, Yahoo, AG News)~\citep{wang2023olora} and the 15-task sequence of
Progressive Prompts~\citep{razdaibiedina2023progressive} are the de-facto standards. TRACE~\citep{wang2023trace}
targets instruction-tuned large language models with generative tasks and also measures the loss of general
and instruction-following abilities. SAPT reports results on two continual-learning benchmarks and across model sizes from 770M to
13B parameters~\citep{zhao2024sapt}. Knowledge-preservation methods are evaluated on downstream task accuracy together with
retained world knowledge or general benchmarks~\citep{yang2024corda,tang2026loranull}; safety methods report harmful
scores next to task accuracy~\citep{hsu2024safelora,zhang2026guardspace}. The three communities rarely share
a benchmark, which makes it hard to tell whether a protection mechanism transfers from one goal to another.

\begin{figure*}[t]
\centering
\resizebox{\linewidth}{!}{
\begin{tikzpicture}[
    font=\footnotesize, >={Stealth[length=4pt]},
    goal/.style={draw=#1, fill=#1!12, rounded corners=2pt, align=center, text width=6.0cm, inner sep=3pt,
                 font=\footnotesize\bfseries, text=#1!70!black},
    q/.style={draw=black!55, fill=black!4, rounded corners=6pt, align=center, text width=2.3cm, inner sep=3pt,
              minimum height=1.05cm},
    leaf/.style={draw=#1, fill=#1!6, rounded corners=1pt, align=left, text width=3.2cm, inner sep=3pt,
                 minimum height=1.05cm},
    lab/.style={font=\scriptsize\itshape, text=black!60},
    arr/.style={->, black!55},
  ]
  \def\dx{3.65}  
  \def\dy{1.95}  

  \node[draw=black!60, fill=white, rounded corners=2pt, font=\small\bfseries, inner sep=4pt] (root)
    at (8.95, 1.8) {What must the adapted model keep?};

  \node[goal=clblue] (g1) at (1.85, 0.75) {Earlier tasks (continual learning)};
  \node[q] (c1) at (0, -0.5) {Samples of earlier tasks may be stored?};
  \node[leaf=clblue] (l1) at (\dx, -0.5) {Replay at a matched buffer size, or estimate $S$ from the samples (OSW)};
  \node[q] (c2) at (0, -0.5-\dy) {Old outputs must stay fixed during training?};
  \node[leaf=clblue] (l2) at (\dx, -0.5-\dy) {Soft projection or penalty (SGP, O-LoRA); compare with tuned EWC};
  \node[q] (c3) at (0, -0.5-2*\dy) {Many tasks in the sequence?};
  \node[leaf=clblue] (l3) at (\dx, -0.5-2*\dy) {Hard projection or a parametrized null space (GPM, InfLoRA, NESS)};
  \node[leaf=clblue] (l4) at (\dx, -0.5-3*\dy) {As above plus a budget: decay, rank cap or release (SGP, TRGP); report LA by position};
  \draw[arr] (c1) -- node[lab, above] {yes} (l1);
  \draw[arr] (c1) -- node[lab, right] {no} (c2);
  \draw[arr] (c2) -- node[lab, above] {no} (l2);
  \draw[arr] (c2) -- node[lab, right] {yes} (c3);
  \draw[arr] (c3) -- node[lab, above] {no} (l3);
  \draw[arr] (c3) |- node[lab, pos=0.25, right] {yes} (l4);

  \def\xk{7.0}
  \node[goal=kporange] (g2) at (\xk+1.85, 0.75) {Pretrained knowledge};
  \node[q] (k1) at (\xk, -0.5) {Data representing the knowledge available?};
  \node[leaf=kporange] (m1) at (\xk+\dx, -0.5) {Activation subspace of that data (LoRA-Null, CorDA, SC-LoRA)};
  \node[leaf=kporange] (m2) at (\xk+\dx, -0.5-\dy) {Weight directions as a proxy (MiLoRA, OPLoRA)};
  \draw[arr] (k1) -- node[lab, above] {yes} (m1);
  \draw[arr] (k1) |- node[lab, pos=0.25, right] {no} (m2);

  \def\xs{14.0}
  \node[goal=saqua] (g3) at (\xs+1.85, 0.75) {Safety alignment};
  \node[q] (s1) at (\xs, -0.5) {Adapter can be (re)trained with a constraint?};
  \node[leaf=saqua] (n1) at (\xs+\dx, -0.5) {Safety module or projection (SaLoRA, GuardSpace, OGPSA)};
  \node[leaf=saqua] (n2) at (\xs+\dx, -0.5-\dy) {Post-hoc correction of the finished adapter (Safe LoRA)};
  \draw[arr] (s1) -- node[lab, above] {yes} (n1);
  \draw[arr] (s1) |- node[lab, pos=0.25, right] {no} (n2);

  \foreach \g/\q in {g1/c1, g2/k1, g3/s1} {
    \draw[arr] (root.south) -- (\g.north);
    \draw[arr] (\g.south -| \q.north) -- (\q.north);
  }

  \node[draw=black!45, dashed, rounded corners=2pt, fill=black!2, align=left, text width=12.9cm, inner sep=4pt,
        font=\footnotesize] at (\xk+5.4, -0.5-2.9*\dy)
    {\textbf{In every case.} With Adam or Muon, parametrize the allowed subspace or constrain the update itself,
     not only the gradient (Table~\ref{tab:enforce}); log the share of each update that survives, and report
     learning accuracy next to final accuracy (\S\ref{sec:eval}).};
\end{tikzpicture}}
\caption{A guide to choosing a kind of subspace protection. Rounded grey boxes are questions; coloured boxes name
the kind of method and examples from Table~\ref{tab:taxonomy}. The guide reflects the trade-offs discussed in
\S\ref{sec:axes} and \S\ref{sec:plasticity}, not a benchmark of the methods against each other.}
\label{fig:guide}
\end{figure*}
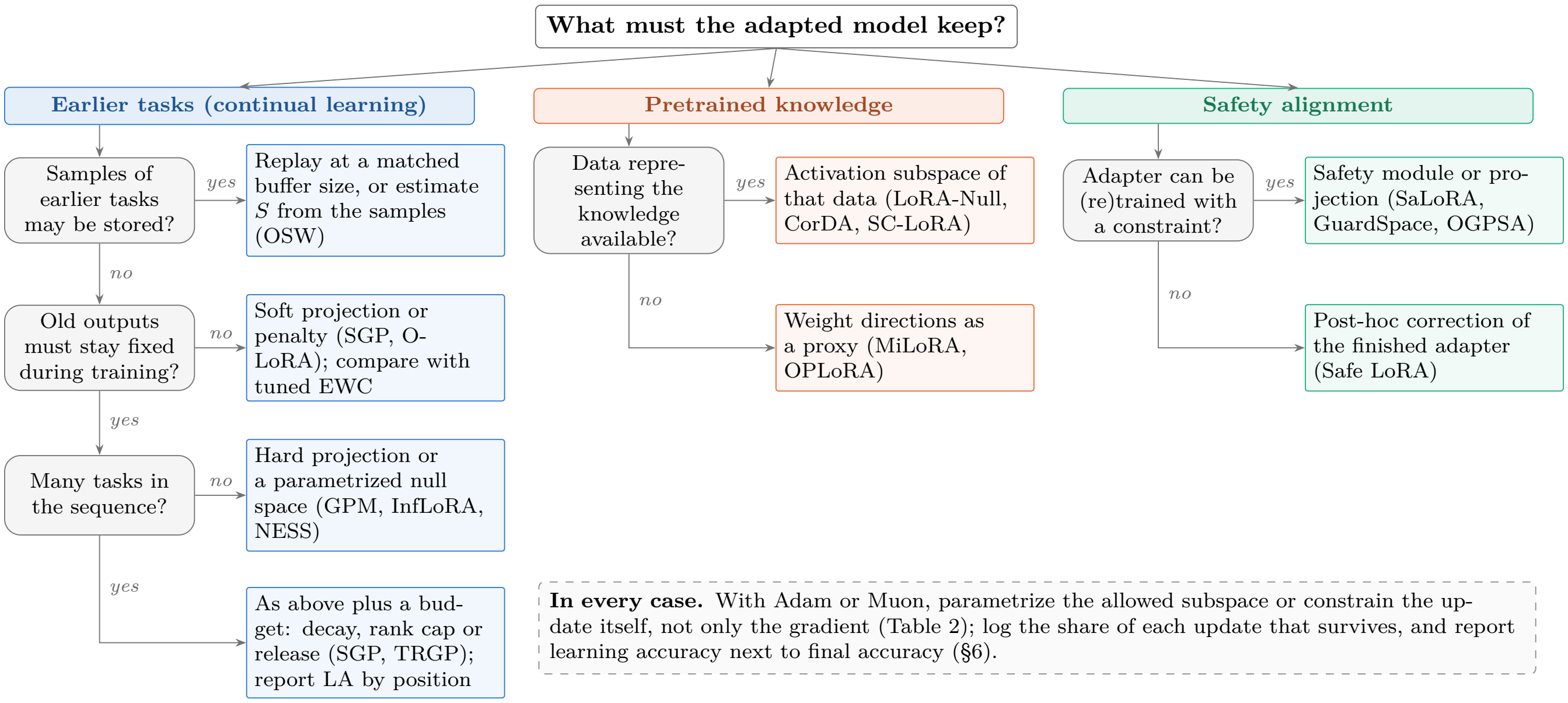

\paragraph{Choosing a method.} Figure~\ref{fig:guide} condenses the design axes into a guide for practitioners. The
first question is what must be kept, because it decides which reference data exist; the next questions concern
what may be stored, how strict the guarantee must be, and how long the sequence is.

\paragraph{Recommendations.} Based on the formulation and the case study, we suggest the following.
\begin{enumerate}[leftmargin=*]
  \item \textbf{Report learning accuracy} next to final accuracy and forgetting, and ideally its gap to sequential
        fine-tuning by task position. This separates stability from plasticity.
  \item \textbf{Separate data-free from data-storing methods.} Compare replay at matched or fixed buffer sizes and report
        the share of replayed data.
  \item \textbf{Include long sequences.} Accumulating methods can look strong on 3--4 tasks and weak on 15.
  \item \textbf{Tune baselines.} A task-level EWC with a tuned $\lambda$ outperformed both subspace baselines on every benchmark of the
        case study. Untuned regularization baselines overstate the gains of new methods.
  \item \textbf{Use paired tests over orders and seeds.} Differences of a fraction of a point are common; with three
        orders and three seeds, an exact sign-flip test on paired runs is cheap and avoids over-claiming.
  \item \textbf{Report the protected dimension.} The rank of the protected subspace per layer, and the share of each update
        that survives projection, are cheap to log and make the plasticity cost interpretable.
  \item \textbf{Keep the head in mind.} In classification, report whether the output head is shared, frozen or protected.
        Freezing it changes the ranking of methods.
\end{enumerate}

\section{Open Problems}\label{sec:open}

\paragraph{Budgets for the protected subspace.} Accumulation makes plasticity fall with the number of tasks.
Decaying memories, rank caps per layer, merging of similar task subspaces, and releasing directions that
no longer matter (as SGP and TRGP do partially~\citep{saha2023sgp,lin2022trgp}) are natural remedies. A principled
budget would trade the forgetting it allows against the plasticity it frees.

\paragraph{Choosing the reference data.} Existing methods protect all inputs of a task, a hand-chosen calibration
set, or weight directions. It is open which samples are worth protecting. Candidates include all samples,
correctly predicted ones, confident ones, and ones resembling the model's own outputs~\citep{wu2025lowppl,marek2026forgetting}. The
answer may differ between continual learning, where earlier tasks define the target, and knowledge or safety
preservation, where the target is a behavior.

\paragraph{Moving targets.} The subspaces that matter drift during training~\citep{zhang2025doc,springer2026collapse}.
Tracking them online is more expensive than estimating them once, and it is unclear how often re-estimation pays off.

\paragraph{Task-agnostic and generative settings.} Most results on language models are task-incremental
classification. Class-incremental settings and open-ended generation, where outputs share one vocabulary and
interference is harder to localize, are much less studied~\citep{wang2023trace,shi2024llmclsurvey}.

\paragraph{One mechanism, three goals.} A single model is fine-tuned many times over its lifetime. It should keep earlier
tasks, pretrained knowledge and alignment at once. Methods that protect all three with one subspace budget, and
benchmarks that measure all three, do not yet exist.

\paragraph{Constraints and optimizers.} Guarantees for subspace protection are stated for the update, but the
update is produced by an adaptive optimizer whose scaling ignores the constraint. How much of each step
survives a projection, how this share changes as the protected subspace grows, and whether parametrizing the
allowed subspace instead changes the stability--plasticity trade-off at equal adapter size are rarely
measured; Figure~\ref{fig:cost} is one such measurement, for a single method and benchmark. Reporting the surviving share of the update alongside accuracy would make methods with different
enforcement comparable.

\paragraph{Beyond first order.} Projection guarantees concern one layer, first order, and inputs inside the protected
subspace. Bounds that link these guarantees to the model's predictions, for example through prediction margins on
the protected samples, would put the field on firmer ground~\citep{steele2026geometry}.

\paragraph{Scale and cost.} Covariance trackers cost $O(d^2)$ memory per layer and an eigendecomposition per refresh.
Evidence at the scale of 7B parameters and above is limited for most subspace methods, and their overhead relative to
regularization and replay is rarely reported.

\section{Conclusion}
Continual learning, knowledge-preserving fine-tuning and safety preservation share a mechanism. Each estimates a subspace
from reference data and keeps parameter-efficient updates out of it. Organizing methods by what they protect, where,
how, and for how long makes their differences explicit and shows a common cost. Protected directions are lost to learning,
and the loss accumulates over long sequences. Reporting learning accuracy, separating data-free from data-storing methods,
and testing on long sequences would make this cost visible. Bounding it is, in our view, the main open problem of the field.

\bibliographystyle{plainnat}
\bibliography{refs}

\onecolumn
\appendix
\section{Model and Datasets of the Case Study}\label{app:data}
Table~\ref{tab:data} lists the model and the datasets of the case study in \S\ref{sec:plasticity}, as loaded from the
Hugging Face Hub. GLUE and SuperGLUE keep their test labels hidden, so their validation sets serve for evaluation; MNLI
uses the matched validation set. The Amazon reviews are the English part of the Multilingual Amazon Reviews
Corpus~\citep{keung2020marc} (five star classes), read from its Parquet conversion. O-LoRA's CL-4 uses the Amazon
review data of \citet{zhang2015character}; both are five-way rating classification of English Amazon reviews, but the
samples differ, so our CL-4 accuracies are not directly comparable to published numbers.

\begin{table}[h]
\centering
\caption{Model and datasets of the case study (\S\ref{sec:plasticity}), with their Hugging Face sources. Config = the
subset of a multi-task repository; split = the evaluation split (val.\ = validation) (training always uses the training split).}
\label{tab:data}
\footnotesize
\setlength{\tabcolsep}{4pt}
\begin{tabular}{@{}lllll@{}}
\toprule
Name & Used in & Config & Split & Source \\
\midrule
\multicolumn{5}{@{}l}{\emph{Model}} \\
RoBERTa-base~\citep{liu2019roberta} & all & -- & -- & \href{https://huggingface.co/FacebookAI/roberta-base}{\texttt{huggingface.co/FacebookAI/roberta-base}} \\
\addlinespace[3pt]
\multicolumn{5}{@{}l}{\emph{Datasets}} \\
SST-2~\citep{socher2013sst} & CL-3/15 & \texttt{sst2} & val. & \href{https://huggingface.co/datasets/nyu-mll/glue}{\texttt{huggingface.co/datasets/nyu-mll/glue}} \\
MNLI~\citep{williams2018mnli} & CL-3/15 & \texttt{mnli} & val.\ matched & \href{https://huggingface.co/datasets/nyu-mll/glue}{\texttt{huggingface.co/datasets/nyu-mll/glue}} \\
QQP~\citep{wang2019glue} & CL-15 & \texttt{qqp} & val. & \href{https://huggingface.co/datasets/nyu-mll/glue}{\texttt{huggingface.co/datasets/nyu-mll/glue}} \\
RTE~\citep{wang2019glue} & CL-15 & \texttt{rte} & val. & \href{https://huggingface.co/datasets/nyu-mll/glue}{\texttt{huggingface.co/datasets/nyu-mll/glue}} \\
AG News~\citep{zhang2015character} & CL-3/4/15 & -- & test & \href{https://huggingface.co/datasets/fancyzhx/ag_news}{\texttt{huggingface.co/datasets/fancyzhx/ag\_news}} \\
DBpedia~\citep{zhang2015character} & CL-4/15 & -- & test & \href{https://huggingface.co/datasets/fancyzhx/dbpedia_14}{\texttt{huggingface.co/datasets/fancyzhx/dbpedia\_14}} \\
Yahoo Answers~\citep{zhang2015character} & CL-4/15 & -- & test & \href{https://huggingface.co/datasets/community-datasets/yahoo_answers_topics}{\texttt{huggingface.co/datasets/community-datasets/yahoo\_answers\_topics}} \\
Amazon~\citep{keung2020marc} & CL-4/15 & \texttt{en} & test & \href{https://huggingface.co/datasets/mteb/amazon_reviews_multi}{\texttt{huggingface.co/datasets/mteb/amazon\_reviews\_multi}} \\
Yelp~\citep{zhang2015character} & CL-15 & -- & test & \href{https://huggingface.co/datasets/Yelp/yelp_review_full}{\texttt{huggingface.co/datasets/Yelp/yelp\_review\_full}} \\
IMDB~\citep{maas2011imdb} & CL-15 & -- & test & \href{https://huggingface.co/datasets/stanfordnlp/imdb}{\texttt{huggingface.co/datasets/stanfordnlp/imdb}} \\
BoolQ~\citep{clark2019boolq} & CL-15 & \texttt{boolq} & val. & \href{https://huggingface.co/datasets/aps/super_glue}{\texttt{huggingface.co/datasets/aps/super\_glue}} \\
CB~\citep{demarneffe2019cb} & CL-15 & \texttt{cb} & val. & \href{https://huggingface.co/datasets/aps/super_glue}{\texttt{huggingface.co/datasets/aps/super\_glue}} \\
COPA~\citep{roemmele2011copa} & CL-15 & \texttt{copa} & val. & \href{https://huggingface.co/datasets/aps/super_glue}{\texttt{huggingface.co/datasets/aps/super\_glue}} \\
MultiRC~\citep{khashabi2018multirc} & CL-15 & \texttt{multirc} & val. & \href{https://huggingface.co/datasets/aps/super_glue}{\texttt{huggingface.co/datasets/aps/super\_glue}} \\
WiC~\citep{pilehvar2019wic} & CL-15 & \texttt{wic} & val. & \href{https://huggingface.co/datasets/aps/super_glue}{\texttt{huggingface.co/datasets/aps/super\_glue}} \\
\bottomrule
\end{tabular}
\end{table}

\end{document}